\documentclass{article}

\usepackage{arxiv}
\usepackage[utf8]{inputenc}
\usepackage[T1]{fontenc}
\usepackage{hyperref}
\usepackage{url}
\usepackage{booktabs}
\usepackage{amsfonts}
\usepackage{nicefrac}
\usepackage{microtype}
\usepackage{type1cm}
\usepackage{graphicx}
\usepackage{amsmath}
\usepackage{amssymb}
\usepackage{array}
\newcolumntype{P}[1]{>{\centering\arraybackslash}p{#1}}
\usepackage{multirow}
\usepackage{subcaption}
\hypersetup{
  hidelinks,
  pdftitle={Temporal Prediction and Perception-Guided Compression of Roadside LiDAR Features for Cooperative 3D Detection and Tracking},
  pdfauthor={Zhenwei Yang, Ruiguo Liu, Yibo Ai, Weidong Zhang},
  pdfsubject={Cooperative 3D detection and tracking},
  pdfkeywords={Cooperative perception, roadside LiDAR, temporal prediction, feature compression}
}

\title{Temporal Prediction and Perception-Guided Compression of Roadside LiDAR Features for Cooperative 3D Detection and Tracking}

\author{
  Zhenwei Yang \\
  National Center for Materials Service Safety\\
  \makebox[0.47\textwidth]{University of Science and Technology Beijing}\\
  Beijing 100083, China \\
  \texttt{yangzhenwei@ustb.edu.cn} \\
  \And
  Ruiguo Liu \\
  CATARC Automotive Test Center\\
  (Hulunbuir) Co., Ltd.\\
  Hulunbuir, Inner Mongolia Autonomous Region, China\\
  \texttt{liuruiguo@catarc.ac.cn} \\
  \AND
  Yibo Ai\thanks{Yibo Ai and Weidong Zhang are the corresponding authors.} \\
  National Center for Materials Service Safety\\
  \makebox[0.47\textwidth]{University of Science and Technology Beijing}\\
  Beijing 100083, China \\
  \texttt{ybai@ustb.edu.cn} \\
  \And
  Weidong Zhang\footnotemark[1] \\
  National Center for Materials Service Safety\\
  \makebox[0.47\textwidth]{University of Science and Technology Beijing}\\
  Beijing 100083, China \\
  \texttt{wdzhang@ustb.edu.cn}\\
  \texttt{zwdpaper@163.com}
}

\begin{document}
\maketitle
\raggedbottom

\begin{abstract}
Roadside LiDAR provides geometric information on vehicles that are occluded or outside the field of view of an onboard camera. During transmission, a moving vehicle may travel several meters from its observed position. In this article, we propose a temporal prediction and perception-guided compression method for cooperative 3D detection and tracking under a limited message budget. Given a scheduled query time, the roadside unit estimates a velocity field from two successive scans. A learned gate combines the latest features with those transported to the query time by midpoint integration. To preserve the geometric cues used in camera--LiDAR fusion, we train a multiscale codec with classification and bounding box regression losses from the vehicle perception network. We evaluate the method on real and simulated validation sequences sampled at 10 and 5\,Hz, respectively, with delays of 200 and 400\,ms and budgets of 25,000 and 50,000 bytes. We train separate perception-guided codecs for observed and predicted features. At 400\,ms and 50,000 bytes, replacing the latest observation with the prediction increases the mean average precision for cars from 30.26\% to 45.28\% on the real sequences and from 47.45\% to 53.41\% on the simulated sequences. Average multi-object tracking accuracy increases from 32.78\% to 52.20\% and from 45.39\% to 52.54\%, respectively. The corresponding average multi-object tracking precision values decrease from 1.405 to 1.141\,m and from 1.036 to 0.989\,m. For the predicted features, perception supervision improves all three metrics over reconstruction alone in all eight settings.
\end{abstract}


\section{Introduction}
\label{sec:introduction}
At urban intersections, vehicles approaching from different directions may be occluded by surrounding traffic or lie outside the field of view of the ego vehicle. Through vehicle-to-everything (V2X) communication, a roadside unit (RSU) can share observations of the surrounding traffic with the ego vehicle~\cite{dairv2x,v2xseq,v2xsim}.

\begin{figure}[!htbp]
\centering
\includegraphics[width=0.80\textwidth]{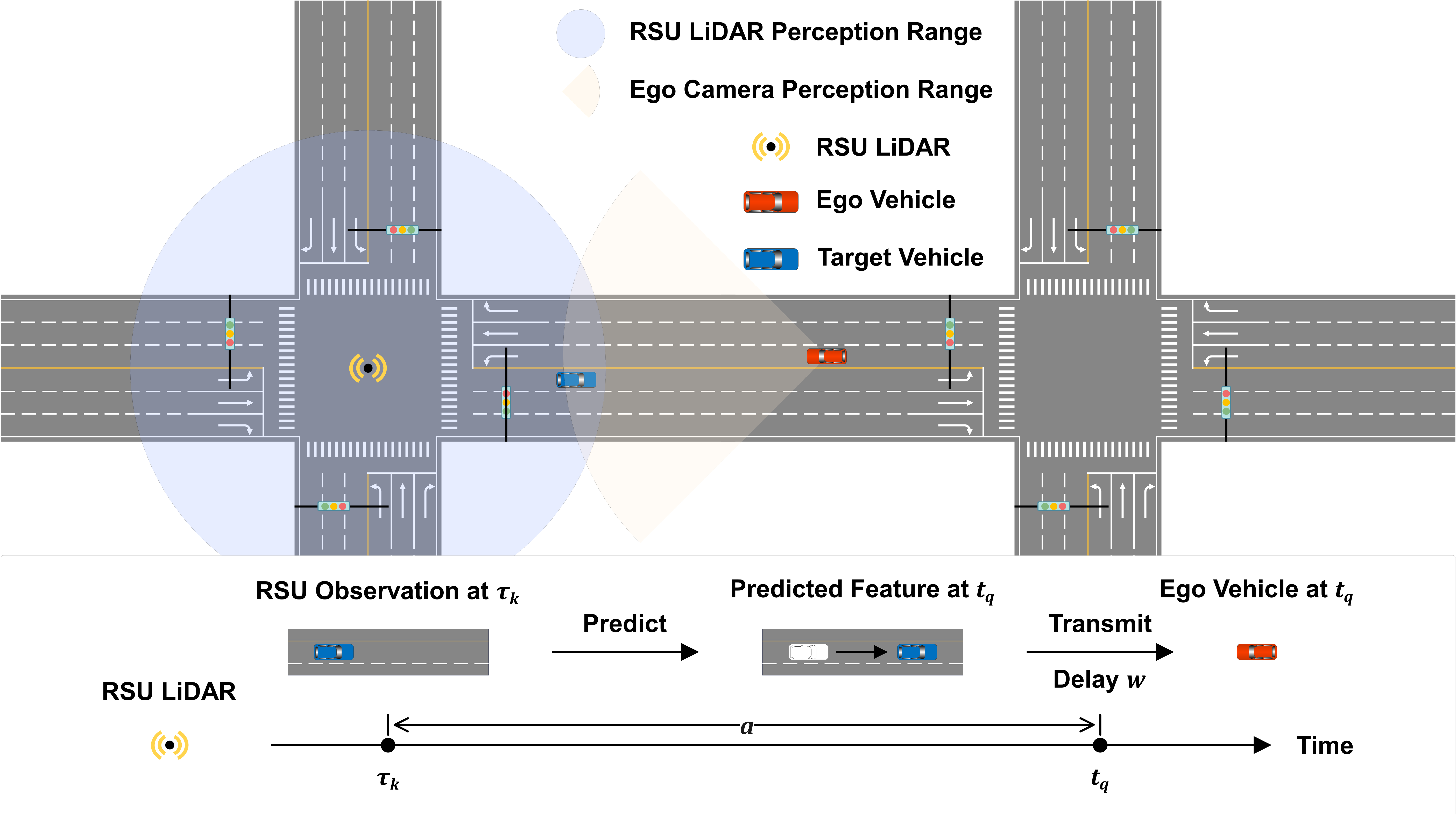}
\caption{\textbf{Vehicle--infrastructure cooperative perception at an intersection.} The shaded regions indicate the coverage of the roadside LiDAR and the field of view of the onboard camera. The blue vehicle moves between the latest available scan at $\tau_k$ and the query time $t_q$. The RSU predicts its features over the interval $a=t_q-\tau_k$ and transmits them to the ego vehicle subject to a communication delay $w$.}
\label{fig:scenario}
\end{figure}

As illustrated in Fig.~\ref{fig:scenario}, the onboard camera captures the appearance of vehicles within its field of view, and the fixed roadside LiDAR measures their positions across successive scans from a different viewpoint.

In our previous work, we proposed cross-modal end-to-end tracking for V2X (XET-V2X)~\cite{xetv2x}, which fuses multiview image and point cloud features through dual-layer spatial cross-attention. Communication delay introduces a further source of misalignment. A vehicle traveling at 10\,m/s moves 4\,m in 400\,ms. Transforming its earlier position into the current ego vehicle frame leaves this displacement unaccounted for.

To compensate for communication delay, FFNet~\cite{ffnet} transmits a roadside feature and its temporal derivative for extrapolation at the vehicle. How2comm~\cite{how2comm} combines spatial feature selection with motion compensation, and CodeFilling~\cite{codefilling} and RDcomm~\cite{rdcomm} employ perception supervision to reduce transmission cost. When a feature and its derivative are compressed separately, they compete for the available bits. Moreover, an error in the reconstructed derivative contributes to the extrapolation error in proportion to the prediction horizon.

In this article, we consider a vehicle that requests a perception result for a specified instant, referred to as the \emph{query time}. Since the RSU knows this instant in advance, it can compensate for motion in the fixed roadside frame and devote the entire message to the predicted features. The ego vehicle decodes the features, aligns them with its current viewpoint, and fuses them with the front-camera features using the receiver of XET-V2X~\cite{xetv2x}.

The contribution of a roadside feature to perception also depends on the onboard observation. For an occluded vehicle, the roadside measurements may provide the main evidence of its position. Similar reconstruction errors at an object boundary and in a background region can therefore have different effects on detection and tracking. We use the classification and bounding box regression losses of the vehicle receiver to guide feature compression.

The contributions of this study are summarized as follows.
\begin{itemize}
\item We propose a method for predicting roadside LiDAR features that accounts for both the scan interval and the prediction horizon. The predictor uses midpoint integration to compensate for motion and a learned gate to combine the transported and observed features.
\item We design a multiscale codec that represents local geometry and scene context at two resolutions. Perception losses propagated through the fixed vehicle receiver guide the reconstruction of features for 3D detection and tracking.
\item We show that, with perception-guided compression and equal message budgets, transmitting predictions improves detection and tracking over transmitting the latest observations. With a fixed feature flow predictor adapted from FFNet~\cite{ffnet}, direct coding of the extrapolation also outperforms every tested allocation between the base feature and its derivative.
\end{itemize}

The remainder of this article is organized as follows.
Section~\ref{sec:related} provides a review of cooperative perception, temporal compensation, and feature compression. Section~\ref{sec:method} presents the proposed temporal prediction and perception-guided compression method. Section~\ref{sec:experiments} describes the experimental settings and analyzes the detection and tracking results. Finally, Section~\ref{sec:conclusion} concludes this article.

\section{Related Work}
\label{sec:related}

\subsection{Cooperative representations and communication}
Feature-level cooperation allows vehicles and roadside units to exchange intermediate representations of a traffic scene. Representative approaches include point cloud feature fusion in F-Cooper~\cite{fcooper}, compressed feature exchange for joint perception and prediction in V2VNet~\cite{v2vnet}, and collaboration graph learning through knowledge distillation in DiscoNet~\cite{disconet}. To reduce unnecessary communication, Who2com~\cite{who2com} selects partners through a learned handshake, whereas When2com~\cite{when2com} groups agents and determines when they should communicate.

At the receiver, V2X-ViT~\cite{v2xvit} and CoBEVT~\cite{cobevt} employ Transformers for cooperative 3D object detection and bird's-eye-view (BEV) semantic segmentation, respectively. CoAlign~\cite{coalign} addresses spatial misalignment caused by pose errors. Even with accurate sensor poses, a moving car may change position between the roadside and onboard observations.

OPV2V~\cite{opv2v} and V2X-Sim~\cite{v2xsim} provide simulated multiagent observations. Real-world datasets include vehicle--infrastructure pairs in DAIR-V2X~\cite{dairv2x} and V2X-Seq~\cite{v2xseq}, vehicle pairs in V2V4Real~\cite{v2v4real}, multiple vehicles and roadside units in V2X-Real~\cite{v2xreal}, and roadside sensor networks in RCooper~\cite{rcooper}. We use the sequential observations in V2X-Seq-SPD (SPD)~\cite{v2xseq} and V2X-Sim (Sim)~\cite{v2xsim} to examine the effect of communication delay on detection and tracking.

\subsection{Temporal compensation and transmitted representations}
To compensate for communication delay, SyncNet~\cite{syncnet} jointly predicts features and attention maps from previous frames. CoBEVFlow~\cite{cobevflow} estimates the motion of individual regions from observations acquired at irregular intervals, and MRCNet~\cite{mrcnet} incorporates motion cues into multiscale feature fusion. In LRCP~\cite{lrcp}, the estimated feature flow adjusts the sampling locations of deformable attention. For asynchronous camera and LiDAR observations, AsyncBEV~\cite{asyncbev} estimates cross-modal flow to align the two BEV representations.

Several approaches transmit motion information along with the observed features. FFNet~\cite{ffnet} estimates a temporal derivative from two successive roadside scans and transmits both the base feature and its derivative for extrapolation at the vehicle. For cooperative tracking, FF-Tracking~\cite{v2xseq} compresses both the static features and their feature flow. How2comm~\cite{how2comm} transmits selected features together with flow and scale information, whereas CoFormerNet~\cite{coformernet} aggregates past roadside observations before compression and fuses the decoded features at the vehicle.

For a query time known in advance, the roadside unit can extrapolate before encoding and transmit a single prediction. We adapt the derivative predictor of FFNet~\cite{ffnet} to compare direct coding of the extrapolated feature with separate coding of the base feature and its derivative.

\subsection{Perception-guided feature compression}
Learned image compression jointly optimizes the analysis and synthesis transforms under a rate--distortion objective~\cite{balle2017}. Subsequent studies improved the probability estimates used for entropy coding through scale hyperpriors~\cite{balle2018}, joint autoregressive and hierarchical priors~\cite{minnen2018}, and discretized Gaussian mixture models~\cite{cheng2020}. Conditional autoencoders support variable-rate compression~\cite{choi2019}, while vector quantization represents features by indices into a learned codebook~\cite{vqvae}. For split inference, the Entropic Student~\cite{entropicstudent} combines knowledge distillation with a learned bottleneck to compress intermediate features.

In cooperative perception, the information available to the receiving vehicle influences the choice of features to transmit. Where2comm~\cite{where2comm} selects spatial regions according to confidence and request maps. WhisperNet~\cite{whispernet} uses saliency information from the senders to allocate the communication budget among agents and features. CodeFilling~\cite{codefilling} learns a codebook under reconstruction and detection supervision to supply missing information, and RDcomm~\cite{rdcomm} incorporates the perception task into rate--distortion optimization and selects complementary features. For cooperative tracking, CoopTrack~\cite{cooptrack} exchanges sparse instance features for association across agents.

In our setting, the receiver estimates the 3D positions of vehicles from both the decoded prediction and an onboard image. The classification and regression losses after fusion allow us to assess which errors in the predicted roadside features affect these estimates.

\subsection{Camera--LiDAR and heterogeneous fusion}
Camera--LiDAR fusion often maps image appearance and point cloud geometry to a common BEV representation. Lift--Splat--Shoot~\cite{lss} lifts image features into 3D and aggregates them on the ground plane. BEVDepth~\cite{bevdepth} introduces explicit depth supervision, whereas BEVFormer~\cite{bevformer} uses BEV queries to sample image features across views. The two BEVFusion frameworks proposed by Liu et al.~\cite{bevfusionliu} and Liang et al.~\cite{bevfusionliang} fuse camera and LiDAR features in a common BEV space. TransFusion~\cite{transfusion} uses attention to associate LiDAR proposals with image features, and DeepInteraction~\cite{deepinteraction} maintains a separate representation for each modality throughout fusion. FUTR3D~\cite{futr3d} uses a common set of queries to sample features from different sensors.

In heterogeneous cooperation, agents may use different sensors and feature encoders. HM-ViT~\cite{hmvit} models interactions between vehicles equipped with cameras or LiDAR. HEAL~\cite{heal} trains new encoders to align their outputs with a shared feature space while keeping the fusion network fixed. GenComm~\cite{gencomm} uses conditional diffusion to generate features in the receiver's semantic space from the transmitted spatial information.

Our previous work, XET-V2X~\cite{xetv2x}, integrates multimodal fusion and temporal modeling for cooperative 3D detection and tracking. In this study, the roadside unit encodes point clouds using PointPillars~\cite{pointpillars}, and the vehicle employs multiscale deformable attention~\cite{deformabledetr} to sample features around projected reference points. We adapt the fusion network and the detection and tracking heads of XET-V2X~\cite{xetv2x} to each dataset. We keep these components fixed to study the effects of roadside prediction and compression on the same vehicle receiver.

\section{Method}
\label{sec:method}

\subsection{Problem formulation}
Consider a fixed RSU equipped with a LiDAR sensor and an ego vehicle equipped with a front camera. In scene $s$, the RSU acquires a sequence of point clouds $X_i$ at times $\tau_i$, where $\tau_1<\cdots<\tau_{n_s}$. For each query $q$, the ego vehicle specifies the time $t_q$ at which the scene is to be perceived. We simulate a communication delay $w$ by comparing the recorded acquisition times with $t_q$ on a common time axis. This delay excludes processing and queuing times. A scan acquired at $\tau_i$ can contribute to the query only if it can reach the vehicle by $t_q$. Accordingly, we define the available history, the sampling interval, and the prediction horizon as
\begin{equation}
\label{eq:history}
\begin{aligned}
\mathcal H_q&=\{i\in\mathcal I_s:\tau_i+w\leq t_q\},\\
k&=\max\mathcal H_q,\qquad h=\tau_k-\tau_{k-1},\\
a&=t_q-\tau_k\geq w,
\end{aligned}
\end{equation}
where $\mathcal I_s=\{1,\ldots,n_s\}$ indexes the $n_s$ scans in scene $s$ and $\mathcal H_q$ contains the indices of the scans available under a prescribed delay $w\in\{0.2,0.4\}$\,s. For a nonempty history, $k$ denotes the index of the latest available scan and $a$ denotes the time from its acquisition to the query. When at least two scans are available, $h$ denotes the interval between the two most recent acquisitions. We express all time intervals in seconds.

\begin{figure}[!htbp]
\centering
\includegraphics[width=0.75\textwidth,trim=284bp 78bp 277bp 77bp,clip]{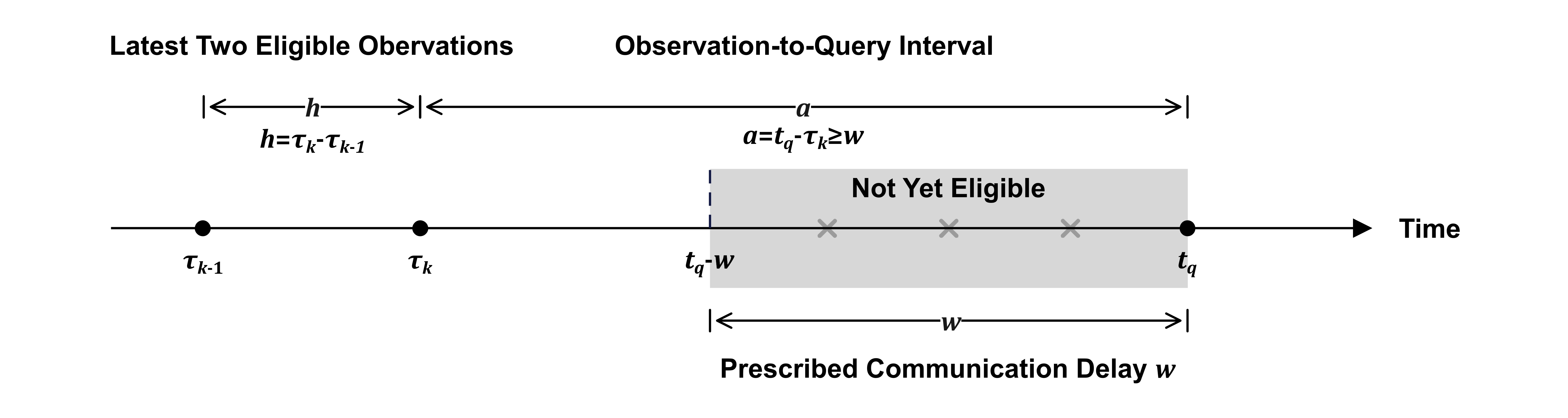}
\caption{\textbf{Roadside scan selection for a vehicle query.} The last two scans acquired by $t_q-w$ are separated by $h$. Crosses mark scans that arrive too late. The gap between $\tau_k$ and the cutoff extends the prediction horizon $a$ beyond the delay $w$.}
\label{fig:observation_timing}
\end{figure}

As shown in Fig.~\ref{fig:observation_timing}, the most recent scan may precede the cutoff $t_q-w$. In this case, the RSU must account for the additional displacement during the interval $a-w$.

At the beginning of a sequence, the RSU transmits the observed features directly if only one scan is available. For an empty history, the RSU sends no message, and the vehicle masks the roadside input and uses the paired image and its existing tracking state.

We transform each point cloud into a common roadside coordinate system $\mathsf R$ using the calibration parameters of the corresponding frame. Motion estimation uses only the scans in $\mathcal H_q$, their timestamps, and the associated calibration parameters. The ego vehicle supplies its pose at $t_q$ and the paired front-camera image $I_q$. For V2X-Seq-SPD~\cite{v2xseq}, we use the timestamp of the vehicle LiDAR annotations as $t_q$ and retain the acquisition time of the paired image.

\subsection{Prediction and compression for a scheduled query}
\begin{figure}[!htbp]
\centering
\includegraphics[width=\linewidth]{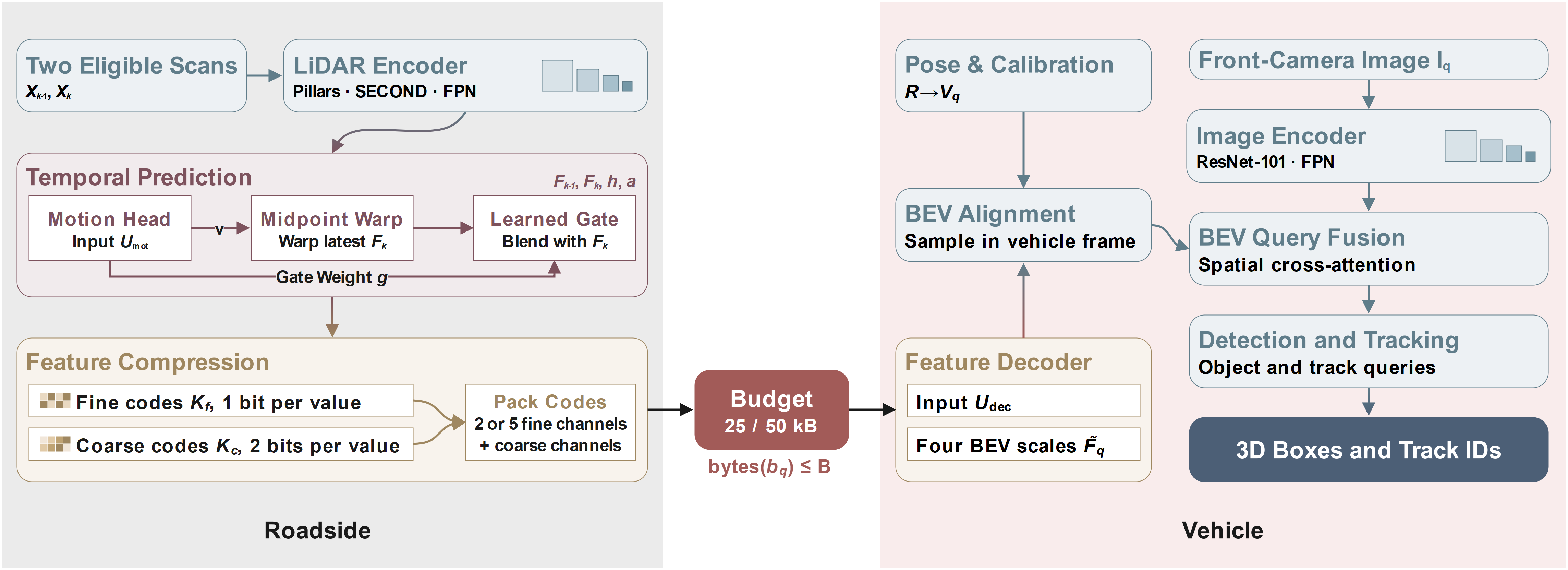}
\caption{\textbf{Architecture of the proposed cooperative perception method.} The RSU predicts multiscale LiDAR features from two successive scans and encodes them in one message. The ego vehicle reconstructs the features and aligns them with the current vehicle frame. The fusion and tracking modules adapted from XET-V2X~\cite{xetv2x} combine the roadside and onboard observations to estimate 3D bounding boxes and track identities.}
\label{fig:model}
\end{figure}

Figure~\ref{fig:model} illustrates the proposed cooperative perception framework. The RSU predicts and compresses LiDAR features in a fixed coordinate system. The ego vehicle decodes the features and accounts for its own pose during alignment and multimodal fusion. Estimating motion in the roadside frame separates the displacement of other vehicles from changes in the viewpoint of the ego vehicle.

Following XET-V2X~\cite{xetv2x}, the RSU extracts a BEV feature pyramid $F_i=\{F_i^{(l)}\}_{l=1}^{L}$ from each point cloud $X_i$ with a fixed PointPillars~\cite{pointpillars} encoder. The pyramid consists of $L=4$ levels, each with $C=256$ channels and spatial dimensions $H_l=W_l=256/2^{l-1}$. Given two or more scans satisfying~\eqref{eq:history}, we express the successive operations at the RSU and the vehicle as
\begin{equation}
\label{eq:pipeline}
\begin{aligned}
\widehat F_q&=\mathcal P_\omega(F_k,F_{k-1},h,a),\\
b_q&=\operatorname{Enc}_\theta(\widehat F_q;B),\qquad \operatorname{bytes}(b_q)\leq B,\\
\widetilde F_q&=\operatorname{Dec}_\theta(b_q),\\
(\widehat Y_q,S_q)&=\mathcal G_{\mathrm{recv}}(I_q,\mathbf T_{\mathsf V_q\leftarrow\mathsf R},\widetilde F_q,S_{\rm prev}),
\end{aligned}
\end{equation}
where $\mathcal P_\omega$ denotes the temporal predictor with parameters $\omega$. It estimates the feature pyramid $\widehat F_q$ at $t_q$ from $F_k$, $F_{k-1}$, $h$, and $a$. The encoder $\operatorname{Enc}_\theta$ and decoder $\operatorname{Dec}_\theta$ constitute the codec with parameters $\theta$. The quantity $\operatorname{bytes}(b_q)$ measures the size of the complete message $b_q$ in bytes, and $B$ is the prescribed upper bound. The receiver $\mathcal G_{\mathrm{recv}}$ aligns the reconstructed pyramid $\widetilde F_q$ with the vehicle frame $\mathsf V_q$ and combines it with the features of $I_q$ to produce the 3D bounding boxes and track identities $\widehat Y_q$. The preceding BEV representation and track queries form the state $S_{\rm prev}$, which the receiver updates to $S_q$ at each query and resets at scene boundaries.

In~\eqref{eq:pipeline}, $\mathbf T_{\mathsf V_q\leftarrow\mathsf R}\in\mathrm{SE}(3)$ denotes the rigid transformation from the roadside frame to the vehicle frame. A point with homogeneous coordinates $\mathbf p_{\mathsf R}^{\mathrm{hom}}$ is mapped to $\mathbf p_{\mathsf V_q}^{\mathrm{hom}}=\mathbf T_{\mathsf V_q\leftarrow\mathsf R}\mathbf p_{\mathsf R}^{\mathrm{hom}}$. The RSU predicts the LiDAR features in $\mathsf R$ before transmission. After decoding, the receiver uses the pose of the ego vehicle at $t_q$ to align the reconstructed pyramid with $\mathsf V_q$. The same transformation applies to all four levels, with the sampling coordinates adjusted for the resolution of each level. The dual-layer cross-attention module of XET-V2X~\cite{xetv2x} employs multiscale deformable attention~\cite{deformabledetr} to aggregate image and LiDAR features around the projected locations.

\subsection{Predicting roadside features at the query time}
\label{sec:temporal_prediction}
The displacement of a moving vehicle between successive scans depends on the sampling interval $h$, whereas the displacement to be compensated for depends on the prediction horizon $a$. Since the two intervals may differ, we estimate a velocity field from the observed changes over $h$ and use it to trace each location at the query time back to its position at $\tau_k$. We train the same predictor architecture separately on the two datasets.

To account for variations in the acquisition times, we concatenate the spatial descriptors of the two scans with their temporal difference per unit time and the encodings of $h$ and $a$. The input to the motion estimation network is given by
\begin{equation}
\label{eq:unified_descriptors}
\begin{aligned}
D_i&=\Pi_{\mathrm{mot},\omega}\!\left(\operatorname{Pool}_{64}(F_i^{(1)})\right),\\
\dot D_k&=\frac{D_k-D_{k-1}}{\max\{h,\varepsilon_h\}},\\
U_{\mathrm{mot}}&=\operatorname{Concat}\!\left(D_k,D_{k-1},\dot D_k,\eta_h,\eta_a\right),\\
\eta_h&=\log\!\left(1+\frac{h}{h_0}\right),\quad
\eta_a=\log\!\left(1+\frac{a}{a_0}\right),
\end{aligned}
\end{equation}
where $i\in\{k-1,k\}$ and $F_i^{(1)}$ is the finest observed feature map. Adaptive average pooling $\operatorname{Pool}_{64}$ gives a grid of at most $64\times64$ cells, and a shared $1\times1$ convolution $\Pi_{\mathrm{mot},\omega}$ projects each cell to a 16-channel descriptor $D_i$. Its backward difference $\dot D_k$ uses a minimum denominator $\varepsilon_h=0.01$\,s. Normalization by $h_0=0.1$\,s and $a_0=0.2$\,s gives dimensionless time encodings $\eta_h,\eta_a$. These are broadcast across the grid and concatenated with the descriptors along the channel axis to form the 50-channel tensor $U_{\mathrm{mot}}$.

From the descriptors and time encodings in~\eqref{eq:unified_descriptors}, the motion head estimates a velocity and a mixing weight at each grid location,
\begin{equation}
\label{eq:unified_motion}
\begin{aligned}
(u_x,u_y,u_g)&=\mathcal M_\omega(U_{\mathrm{mot}}),\\
\mathbf v&=v_{\max}\,[\tanh(u_x),\tanh(u_y)]^{\mathsf T},\\
g&=\sigma(u_g),
\end{aligned}
\end{equation}
where $\mathcal M_\omega$ contains two 32-channel $3\times3$ convolutions with ReLU activations and a three-channel $1\times1$ output convolution. Its outputs $u_x,u_y$ determine planar feature velocity $\mathbf v$ in the roadside frame. The hyperbolic tangent bounds each component by $v_{\max}=30$\,m/s in magnitude. Applying the sigmoid $\sigma$ to the third output $u_g$ gives the mixing gate $g$. The descriptor projection and motion head together have 27,891 parameters.

In~\eqref{eq:unified_motion}, the velocity determines where to sample the latest feature map, and the gate controls the contribution of the sampled feature. For a stationary background region, a small gate limits the effect of an inaccurate velocity estimate.

The grid in the fixed roadside frame spans $[0,102.4]\times[-51.2,51.2]$\,m on SPD~\cite{v2xseq} and $[-51.2,51.2]^2$\,m on Sim~\cite{v2xsim}. At level $l$, columns follow $x$ and rows follow $y$, with spacing $s_l=0.4\cdot2^{l-1}$\,m. Cell $(i,j)$ has center $(x_{\min}+(j+1/2)s_l,y_{\min}+(i+1/2)s_l)$, where indexing starts at zero and the minima are the lower grid bounds. All levels sample the same $64\times64$ velocity field at physical coordinates.

A single displacement estimate based on the velocity at the query location assumes that the velocity remains constant along the sampling path. To account for spatial variations in velocity, we divide the prediction horizon into shorter intervals and evaluate the velocity at the midpoint of each step. We hold the estimated field fixed for the duration of the query. For $a>0$, the backward integration is expressed as
\begin{equation}
\label{eq:midpoint}
\begin{aligned}
N&=\left\lceil\frac{a}{\Delta_{\max}}\right\rceil,\qquad
\delta=\frac{a}{N},\\
\mathbf x_0&=\mathbf x,\\
\mathbf x_{j+\frac12}&=\mathbf x_j-\frac{\delta}{2}\mathbf v(\mathbf x_j),\\
\mathbf x_{j+1}&=\mathbf x_j-\delta\mathbf v\!\left(\mathbf x_{j+\frac12}\right),\\
\phi_a(\mathbf x)&=\mathbf x_N,
\end{aligned}
\end{equation}
where $\mathbf x$ is a query-grid position in meters. The integration divides $a$ into $N$ steps of duration $\delta$, each at most $\Delta_{\max}=0.05$\,s. For $j=0,\ldots,N-1$, the velocity at the current position $\mathbf x_j$ gives an intermediate position $\mathbf x_{j+1/2}$, whose velocity determines the full step to $\mathbf x_{j+1}$. The endpoint $\phi_a(\mathbf x)$ specifies where to sample the latest feature map. Velocity samples use bilinear interpolation with border extension.

At each pyramid level, we use the endpoint in~\eqref{eq:midpoint} to sample the latest feature map and blend the result with the feature at the original location,
\begin{equation}
\label{eq:transport}
\begin{aligned}
m_l(\mathbf x)&=\mathbf 1_{\Omega_l}\!\left(\phi_a(\mathbf x)\right),\\
F_{q,\mathrm{warp}}^{(l)}(\mathbf x)
&=m_l(\mathbf x)\,\mathcal B_l\!\left(F_k^{(l)},\phi_a(\mathbf x)\right),\\
\widehat F_q^{(l)}(\mathbf x)
&=\bigl(1-g_l(\mathbf x)\bigr)F_k^{(l)}(\mathbf x)\\
&\quad+g_l(\mathbf x)F_{q,\mathrm{warp}}^{(l)}(\mathbf x),
\end{aligned}
\end{equation}
where $\Omega_l$ is the rectangle bounded by valid pixel centers at level $l$. Its indicator $\mathbf 1_{\Omega_l}$ yields the binary support mask $m_l$. The operator $\mathcal B_l$ samples $F_k^{(l)}$ at the backtraced position by zero-padded bilinear interpolation. The masked result is the transported feature $F_{q,\mathrm{warp}}^{(l)}$. The gate $g_l$, bilinearly resized to this level, weights its contribution to the prediction $\widehat F_q^{(l)}$. Outside the valid rectangle, only $(1-g_l(\mathbf x))F_k^{(l)}(\mathbf x)$ contributes. At zero horizon the predictor returns $F_k$. Each dataset uses a single trained predictor for its uncompressed and compressed evaluations.

\subsubsection{Supervision for temporal prediction}
During training, a subsequent scan of the same scene provides supervision for the motion-compensated features in~\eqref{eq:transport}. Given two eligible scans, we select the latest acquisition satisfying $\tau_k<\tau_\star\leq t_q$. The interval between $\tau_k$ and $\tau_\star$ determines the training horizon $a_\star$. We omit training queries with no such acquisition. During inference, the predictor uses only the eligible scans and extrapolates over the full interval $a=t_q-\tau_k$.

The feature values at stationary locations may change little between consecutive scans. To emphasize locations where the scene changes, we weight the prediction error according to the difference between a target $F_{\mathrm{tgt}}$ and a reference $F_{\mathrm{ref}}$. For temporal prediction, the estimate $F_{\mathrm{est}}$, target, and reference correspond to $\widehat F_\star$, $F_\star$, and $F_k$, respectively. The resulting channel scales and spatial weights are given by
\begin{equation}
\label{eq:feature_weights}
\begin{aligned}
\gamma_c^{(l)}&=\max\!\left\{
\sqrt{\operatorname{mean}_{n,\mathbf x}\!\left[
\bigl(F_{\mathrm{tgt},n,c}^{(l)}(\mathbf x)\bigr)^2\right]},
\varepsilon_\gamma\right\},\\
d_n^{(l)}(\mathbf x)&=\frac{1}{C}\sum_{c=1}^{C}
\frac{\left|F_{\mathrm{tgt},n,c}^{(l)}(\mathbf x)-F_{\mathrm{ref},n,c}^{(l)}(\mathbf x)\right|}{\gamma_c^{(l)}},\\
\bar d^{(l)}&=\operatorname{mean}_{n,\mathbf x}\!\left[d_n^{(l)}(\mathbf x)\right],\\
\alpha_n^{(l)}(\mathbf x)&=1+\kappa\min\!\left\{
\frac{d_n^{(l)}(\mathbf x)}{\max\{\bar d^{(l)},\varepsilon_d\}},1\right\},
\end{aligned}
\end{equation}
where $n$ indexes batch items, $c$ indexes the $C$ channels and $\mathbf x$ indexes spatial cells on level $l$. The operator $\operatorname{mean}$ averages over its indicated axes. The channel scale $\gamma_c^{(l)}$ is the target root mean square across batch items and spatial cells, with floor $\varepsilon_\gamma=0.1$. The channel-averaged normalized change $d_n^{(l)}(\mathbf x)$ is compared with its batch and spatial mean $\bar d^{(l)}$. With $\varepsilon_d=10^{-6}$ and $\kappa=4$, the resulting spatial weight $\alpha_n^{(l)}(\mathbf x)$ ranges from one to five and applies to every channel at that cell.

The multiscale feature loss and the prediction-training objective are
\begin{equation}
\label{eq:predictor_objective}
\begin{aligned}
E_{n,c}^{(l)}(\mathbf x)&=\rho\!\left(
\frac{F_{\mathrm{est},n,c}^{(l)}(\mathbf x)-F_{\mathrm{tgt},n,c}^{(l)}(\mathbf x)}{\gamma_c^{(l)}}\right),\\
\mathcal L_{\mathrm{feat}}&(F_{\mathrm{est}},F_{\mathrm{tgt}};F_{\mathrm{ref}})\\
&=\frac{1}{L}\sum_{l=1}^{L}
\frac{\operatorname{mean}_{n,c,\mathbf x}\!\left[\alpha_n^{(l)}(\mathbf x)E_{n,c}^{(l)}(\mathbf x)\right]}
{\operatorname{mean}_{n,\mathbf x}\!\left[\alpha_n^{(l)}(\mathbf x)\right]},\\
a_\star&=\tau_\star-\tau_k>0,\\
\widehat F_\star&=\mathcal P_\omega(F_k,F_{k-1},h,a_\star),\\
\mathcal J_{\mathrm{pred}}(\omega)&=\mathcal L_{\mathrm{feat}}(\widehat F_\star,F_\star;F_k),
\end{aligned}
\end{equation}
where $E_{n,c}^{(l)}(\mathbf x)$ is the smooth-$\ell_1$ penalty on the normalized residual. For a scalar residual $e$, this penalty is $\rho(e)=e^2/2$ for $|e|<1$ and $\rho(e)=|e|-1/2$ otherwise. The loss $\mathcal L_{\mathrm{feat}}$ averages the normalized weighted errors over all $L$ levels. The later acquisition time $\tau_\star$ gives the training horizon $a_\star$ and the observed target $F_\star$ for the predicted feature $\widehat F_\star$. The objective $\mathcal J_{\mathrm{pred}}$ updates only predictor parameters $\omega$. The target and reference are detached, and both sensor encoders and the receiver stay fixed.

\subsection{Perception-guided multiscale compression}
\label{sec:perception_codec}
\begin{figure}[!htbp]
\centering
\begin{subfigure}{\linewidth}
  \centering
  \includegraphics[width=\linewidth]{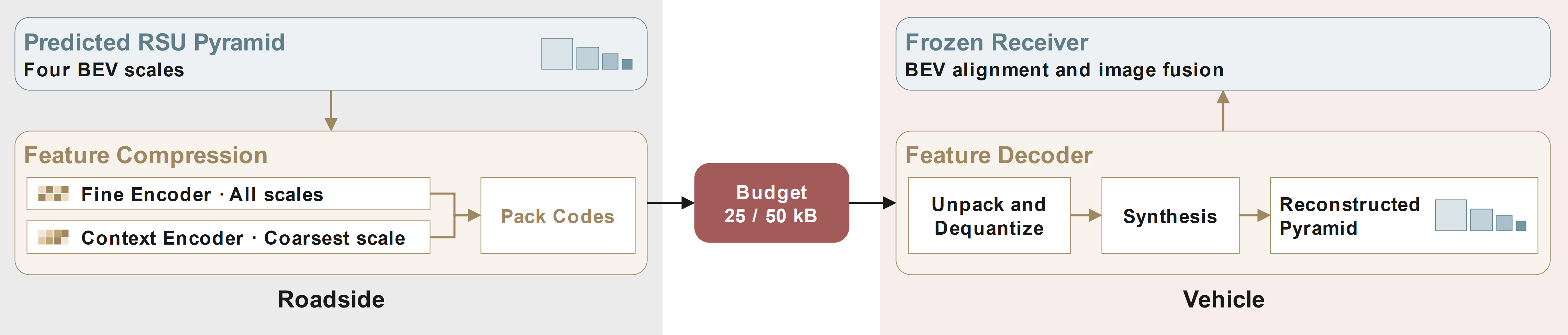}
  \caption{Inference}
  \label{fig:codec_inference}
\end{subfigure}
\par\medskip
\begin{subfigure}{\linewidth}
  \centering
  \includegraphics[width=\linewidth]{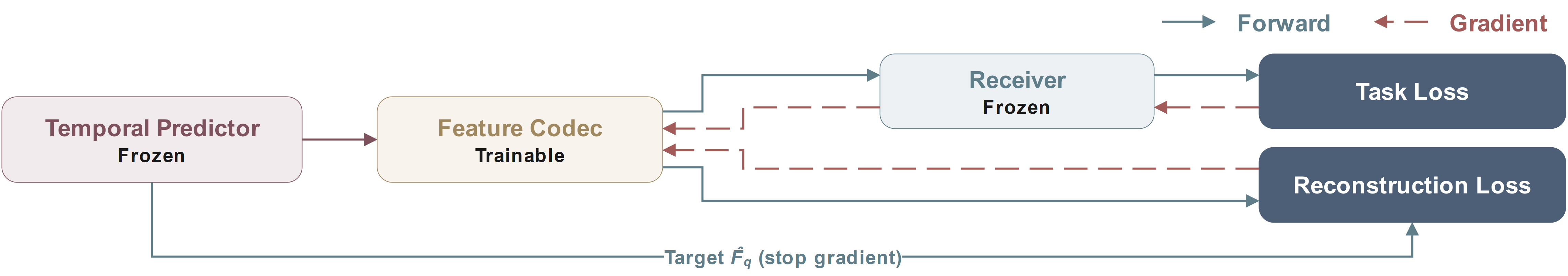}
  \caption{Perception-guided codec adaptation}
  \label{fig:codec_adaptation}
\end{subfigure}
\caption{\textbf{Multiscale feature compression and perception-guided training.} (a) The fine encoder combines four BEV feature levels, and the coarse encoder processes the lowest resolution. The decoder reconstructs the feature pyramid from a single message. (b) Solid and dashed arrows denote forward computation and gradient propagation, respectively. The uncompressed prediction serves as the reconstruction target. The classification and box regression losses provide additional supervision through the fixed vehicle receiver. Only the codec parameters are updated.}
\label{fig:codec}
\end{figure}

As shown in Fig.~\ref{fig:codec}\subref{fig:codec_inference}, the codec preserves local detail and scene context at two resolutions. The coarse representation is common to both budgets. Increasing the budget allows the RSU to transmit additional fine channels. Figure~\ref{fig:codec}\subref{fig:codec_adaptation} illustrates how the vehicle receiver supervises the codec during training.

\subsubsection{Multiscale representation and quantization}
We project the predicted features onto a common grid for fine-scale encoding and use the coarsest feature map directly for the context branch. The two analysis transforms are defined as
\begin{equation}
\label{eq:codec_analysis}
\begin{aligned}
U_{\mathrm{enc}}&=\operatorname{Concat}_{l=1}^{L}\!\left(
\operatorname{Resize}_{256}\!\left(\Pi_{\mathrm{enc},l}(\widehat F_q^{(l)})\right)\right),\\
Z_{\mathrm f}&=\mathcal A_{\mathrm f,\theta}(U_{\mathrm{enc}}),\qquad
Z_{\mathrm c}=\mathcal A_{\mathrm c,\theta}(\widehat F_q^{(L)}),
\end{aligned}
\end{equation}
where $\Pi_{\mathrm{enc},l}$ is a learned $1\times1$ convolution that projects the $C$ channels of level $l$ to 16. The operator $\operatorname{Resize}_{256}$ resizes each projection to $256\times256$ by bilinear interpolation. Concatenating the four projections gives the fine encoder its 64-channel input $U_{\mathrm{enc}}$. The analysis transforms $\mathcal A_{\mathrm f,\theta}$ and $\mathcal A_{\mathrm c,\theta}$ produce the fine latent $Z_{\mathrm f}\in\mathbb R^{5\times256\times256}$ from these combined features and the coarse latent $Z_{\mathrm c}\in\mathbb R^{4\times32\times32}$ directly from the coarsest prediction.

The encoder quantizes each scalar in the two latent tensors from~\eqref{eq:codec_analysis} using
\begin{equation}
\label{eq:quantizer}
Q_\beta(z)=\operatorname{round}\!\left((2^\beta-1)\sigma(z)\right),
\end{equation}
where $z$ is a scalar latent value, $\beta$ is its bit depth, $\sigma$ is the sigmoid and $\operatorname{round}$ selects the nearest integer. The code $Q_\beta(z)$ ranges from zero to $2^\beta-1$.

The encoder retains the first $r=2$ fine channels at 25,000 bytes and all $r=5$ at 50,000 bytes. Applying~\eqref{eq:quantizer} at the two bit depths yields one-bit fine codes $K_{\mathrm f}=Q_1(Z_{\mathrm f}[1:r])$ and two-bit coarse codes $K_{\mathrm c}=Q_2(Z_{\mathrm c})$ for transmission in one message. The notation $[1:r]$ includes channels 1 through $r$. After unpacking the codes, the receiver reconstructs the feature pyramid according to
\begin{equation}
\label{eq:codec_synthesis}
\begin{aligned}
\widetilde Z_{\mathrm f}&=K_{\mathrm f},\qquad
\widetilde Z_{\mathrm c}=K_{\mathrm c}/3,\\
U_{\mathrm{dec}}&=\operatorname{Concat}\!\left(
\operatorname{Pad}_5(\widetilde Z_{\mathrm f}),M_r,
\operatorname{Resize}_{256}(\widetilde Z_{\mathrm c})\right),\\
\widetilde F_q&=\mathcal S_\theta(U_{\mathrm{dec}}),
\end{aligned}
\end{equation}
where $\widetilde Z_{\mathrm f}$ and $\widetilde Z_{\mathrm c}$ are the decoded fine and coarse values in $[0,1]$. The operator $\operatorname{Pad}_5$ restores five fine channels by padding unsent channels with zeros. A five-channel mask $M_r$ identifies the transmitted channels. Concatenating the padded fine values, the mask and the four upsampled coarse channels gives the 14-channel input $U_{\mathrm{dec}}$. The synthesis transform $\mathcal S_\theta$ reconstructs all four levels of $\widetilde F_q$.

In the fine encoder, a $3\times3$ convolution reduces the number of channels from 64 to 32, and a $1\times1$ convolution produces five latent channels. The coarse encoder uses a single $1\times1$ convolution. At the vehicle, the decoder derives $M_r$ from the number of transmitted fine channels $r$. Two $3\times3$ convolutions with 32 output channels process the full-resolution input, and three successive stride-two $3\times3$ convolutions generate the remaining resolutions with 32 channels each. A separate linear $1\times1$ projection at each resolution restores the 256 channels expected by the receiver. Each $3\times3$ convolution uses one-cell zero padding and a Gaussian error linear unit (GELU). All other strides are one. The codec contains no normalization layers.

During training, we use the quantized values in the forward pass and approximate the derivative of rounding by one during backpropagation. After dequantization, the gradient with respect to the latent variable passes through the sigmoid. During inference, we pack the quantized values into a message. A one-bit fine channel occupies 8,192 bytes, and the four two-bit coarse channels together occupy 1,024 bytes. The resulting payloads are 17,408 and 41,984 bytes for the two budgets, respectively. The constraint in~\eqref{eq:pipeline} applies to the complete message, including its headers and checksums. In Figs.~\ref{fig:model} and~\ref{fig:codec}, 1\,kB denotes 1,000 bytes.

\subsubsection{Perception supervision for codec adaptation}
To evaluate how compression affects the estimated object classes and locations, we first train the codec to reconstruct the uncompressed prediction. Starting from this common initialization, we compare two objectives for the decoded features in~\eqref{eq:codec_synthesis},
\begin{equation}
\label{eq:codec_objectives}
\begin{aligned}
\mathcal L_{\mathrm{rec}}(\widetilde F_q,\widehat F_q)
&=\mathcal L_{\mathrm{feat}}(\widetilde F_q,\widehat F_q;\widehat F_q),\\
\mathcal J_{\mathrm{rec}}(\theta)&=\lambda_{\mathrm{rec}}\mathcal L_{\mathrm{rec}}(\widetilde F_q,\widehat F_q),\\
\mathcal J_{\mathrm{perc}}(\theta)&=\mathcal L_{\mathrm{task}}(\widehat Y_q,Y_q)
+\lambda_{\mathrm{rec}}\mathcal L_{\mathrm{rec}}(\widetilde F_q,\widehat F_q),
\end{aligned}
\end{equation}
where $\mathcal L_{\mathrm{rec}}$ compares the decoded pyramid $\widetilde F_q$ with the uncompressed prediction $\widehat F_q$. Using this prediction as both target and reference in~\eqref{eq:feature_weights} gives $d_n^{(l)}(\mathbf x)=0$ and $\alpha_n^{(l)}(\mathbf x)=1$, so reconstruction uses a channel-normalized smooth-$\ell_1$ loss. The reconstruction-only objective $\mathcal J_{\mathrm{rec}}$ uses weight $\lambda_{\mathrm{rec}}=0.1$. The perception-guided objective $\mathcal J_{\mathrm{perc}}$ adds the shared detection and tracking head's classification and box regression loss $\mathcal L_{\mathrm{task}}$, evaluated against the query annotations $Y_q$.

We adopt the classification and regression losses of the six-layer detection and tracking decoder in XET-V2X~\cite{xetv2x}. After Hungarian matching, each layer contributes a sigmoid focal loss with weight 2, focusing exponent 2, and class weight 0.25, together with an $\ell_1$ box regression loss with weight 0.25. The two velocity components receive an additional weight of 0.2. For codec adaptation, we initialize the track queries with an empty set and apply supervision to individual frames. For tracking evaluation, we propagate the queries over each complete sequence.

As illustrated in Fig.~\ref{fig:codec}\subref{fig:codec_adaptation}, the reconstruction loss acts directly on the decoded feature pyramid, whereas the classification and regression gradients reach the decoder through the vehicle perception network. We update only the codec parameters. The sensor encoders, temporal predictor, receiver parameters, and normalization statistics remain fixed, and the prediction used as the reconstruction target is detached from the computation graph.

\subsection{Temporal distortion and representation choice}
\label{sec:representation_choice}
\begin{figure}[!htbp]
\centering
\includegraphics[width=0.88\linewidth]{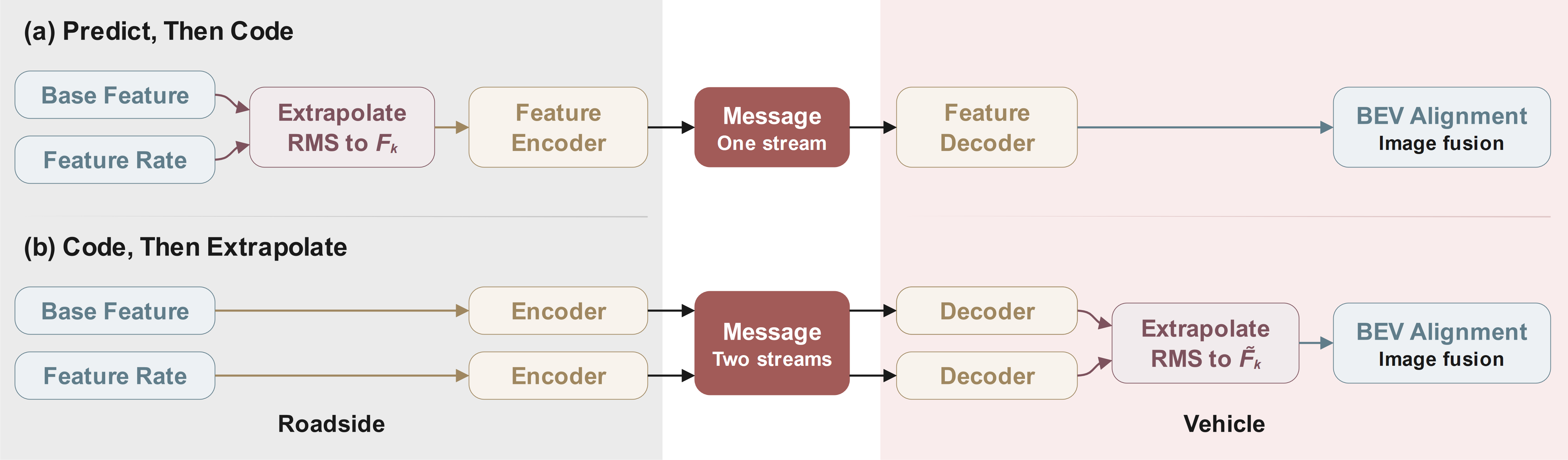}
\caption{\textbf{Coding order with a fixed derivative predictor adapted from FFNet~\cite{ffnet} on SPD~\cite{v2xseq}.} (a) The sender matches the root mean square (RMS) of the extrapolation to the observed base $F_k$ before coding. (b) The vehicle extrapolates from two decoded streams and matches the result to the decoded base $\widetilde F_k$. Both coding orders use the same message budget and vehicle receiver.}
\label{fig:representation_comparison}
\end{figure}

Feature flow methods such as FFNet~\cite{ffnet} and FF-Tracking~\cite{v2xseq} enable the vehicle to extrapolate from a transmitted feature and its temporal derivative. When the query time is known at the RSU, the same extrapolation can be performed before compression. Figure~\ref{fig:representation_comparison} compares the two coding orders on SPD~\cite{v2xseq} using a feature flow predictor adapted from FFNet~\cite{ffnet}. This predictor estimates $\dot F_{k,\mathrm{FF}}$ from two point clouds independently of the gated predictor. In direct coding, the RSU normalizes the extrapolated feature with respect to the observed base before encoding. In separate coding, the vehicle normalizes the extrapolated feature with respect to the decoded base. Section~\ref{sec:representations} evaluates both orders with the same predictor, receiver, and message budget.

To examine how the coding order affects the propagation of reconstruction errors, we define an equivalent rate that reproduces the prediction $\widehat F_q$ from the observed feature $F_k$ over a fixed horizon $a$. Before amplitude normalization, the error of the separate representation satisfies
\begin{equation}
\label{eq:split_error}
\begin{aligned}
\dot F_{a,\mathrm{eq}}&=\frac{\widehat F_q-F_k}{a},\qquad a>0,\\
\mathbf e_{\mathrm{split}}&=\mathbf e_{\mathrm{base}}+a\mathbf e_{\mathrm{rate}},\\
\|\mathbf e_{\mathrm{split}}\|_2^2
&=\|\mathbf e_{\mathrm{base}}\|_2^2+a^2\|\mathbf e_{\mathrm{rate}}\|_2^2\\
&\quad+2a\langle\mathbf e_{\mathrm{base}},\mathbf e_{\mathrm{rate}}\rangle,
\end{aligned}
\end{equation}
where $\dot F_{a,\mathrm{eq}}$ is the equivalent rate over horizon $a$. For this identity, all pyramid levels are flattened and concatenated. The decoding errors are $\mathbf e_{\mathrm{base}}=\widetilde F_k-F_k$ for the base and $\mathbf e_{\mathrm{rate}}=\widetilde{\dot F}_{a,\mathrm{eq}}-\dot F_{a,\mathrm{eq}}$ for the rate. Their combined error is $\mathbf e_{\mathrm{split}}=\widetilde F_k+a\widetilde{\dot F}_{a,\mathrm{eq}}-\widehat F_q$. The Euclidean norm and inner product are denoted by $\|\cdot\|_2$ and $\langle\cdot,\cdot\rangle$.

The equivalent rate in~\eqref{eq:split_error} is defined for a particular query time. It allows us to express a given prediction in terms of a base and a rate without assuming that the gated predictor is linear in time. In this representation, the horizon $a$ multiplies the error in the reconstructed rate. The sign of the inner product determines whether the base and rate errors reinforce or partially cancel each other. The relative detection and tracking performance of the two representations therefore depends on the distortions introduced by the codec and their effects on subsequent multimodal fusion.

\section{Experiments}
\label{sec:experiments}
We evaluate temporal prediction before and after compression and examine how the compression objective affects detection and tracking. We further compare the two coding orders and analyze the contributions of midpoint integration and feature gating.

\subsection{Experimental setup}
\label{sec:setup}
\paragraph{Roadside observations and vehicle queries}
We evaluate the proposed method on V2X-Seq-SPD~\cite{v2xseq} and the vehicle--infrastructure subset of V2X-Sim~\cite{v2xsim}. We follow the sequence partitions of XET-V2X~\cite{xetv2x}. The sequences designated for testing in that study serve as our validation sets for both model selection and evaluation. Training and validation sequences are disjoint.

The real-world data comprise 7,445 training queries from 46 sequences and 3,316 validation queries from 21 sequences. All six intersections occur in both sets. The simulated data consist of 46 training scenes and 19 validation scenes, each containing 100 queries. We sample five training scenes (11, 21, 34, 40, and 83) uniformly without replacement for receiver adaptation, temporal prediction, and codec training. Evaluation covers all 1,900 validation queries. Nine of the eleven validation sites occur in the full training set, and two of the four sites in the five selected scenes also occur in validation. We used validation scenes 15 and 26 during preliminary development.

The prescribed delays of 200 and 400\,ms correspond to two and four nominal sampling intervals on SPD~\cite{v2xseq} at 10\,Hz and to one and two intervals on Sim~\cite{v2xsim} at 5\,Hz. On the real sequences, the timestamp of the vehicle LiDAR annotations defines $t_q$. All 3,316 paired images were acquired after $t_q$, with offsets of 73.7, 98.0, and 127.9\,ms at the 5th, 50th, and 95th percentiles, respectively. We use these image pairs offline and apply the cutoff in~\eqref{eq:history} to the roadside scans. The recorded timestamps yield median prediction horizons of 245.4 and 445.5\,ms. In the simulated sequences, the roadside LiDAR of agent 0 and the front camera of agent 1 are synchronized, so $a=w$ whenever a scan is available. We retain all queries, including those at the beginning of each scene and those with no eligible scans or annotated cars.

\paragraph{Detection, tracking and message size}
We use the evaluation protocol of XET-V2X~\cite{xetv2x} with the \href{https://pypi.org/project/nuscenes-devkit/1.1.11/}{nuScenes devkit 1.1.11}~\cite{nuscenes} and report detection and tracking results for the car category. The evaluation region extends 50\,m from the ego vehicle in the horizontal plane. On Sim~\cite{v2xsim}, the annotations cover the union of the forward sector $x\geq |y|$ in the vehicle frame and a $60\times60$\,m square centered on the roadside sensor.

For 3D object detection, mean average precision (mAP) denotes the average of the car AP values at ground-plane center distance thresholds of 0.5, 1, 2, and 4\,m~\cite{nuscenes,xetv2x}. At each threshold, detections are matched in descending order of confidence to the nearest unmatched car within the threshold. Precision is linearly interpolated at recall levels from 0.11 to 1 in increments of 0.01. The evaluator subtracts 0.1 from each precision value, clips negative values to zero, and divides by 0.9 before averaging.

For multi-object tracking, we report average multi-object tracking accuracy (AMOTA) and average multi-object tracking precision (AMOTP)~\cite{ab3dmot}. The nuScenes evaluation procedure~\cite{nuscenes} uses a center distance threshold of 2\,m and 40 equally spaced recall levels from 0.1 to 1. AMOTA averages the recall-adjusted tracking accuracy, whereas AMOTP averages the mean center distance of matched objects over these levels. An unattained recall level contributes zero to accuracy and 2\,m to precision. Thus, a lower AMOTP can result from improved localization, greater recall coverage, or both.

Higher mAP and AMOTA (\%) and lower AMOTP (m) indicate better performance. We compute differences in mAP and AMOTA from the unrounded values and express them in percentage points. Message size includes the payload, headers, and checksums of the complete application message.

\paragraph{Training and model selection}
For each dataset, we initialize the receiver with the corresponding XET-V2X~\cite{xetv2x} model trained on the full training set. On SPD~\cite{v2xseq}, we retain the roadside LiDAR calibration and sensor embedding, fix both sensor encoders, and train the fusion network and task heads for one epoch. On Sim~\cite{v2xsim}, we adapt the receiver to the front camera and roadside LiDAR for one epoch on the five selected scenes. We set the prescribed delay to zero during adaptation and subsequently fix the receiver throughout predictor and codec training.

We optimize the temporal predictor in~\eqref{eq:predictor_objective} using AdamW for 14,470 updates, with a learning rate and weight decay of $10^{-4}$ each. This corresponds to one pass over the 14,470 real training pairs. For the 975 simulated pairs, we reshuffle the samples before each pass and use 14 full passes followed by 820 additional pairs. To select a common architecture, we give equal weight to the mAP values obtained for each dataset, delay, and training initialization. We consider three initializations for architecture selection and use one prespecified initialization for the subsequent comparisons. Each dataset uses a single trained predictor for both delays and both message budgets.

We train separate codecs for the latest observed features and the predicted features. Each codec is first trained for 14,567 updates with a unit weight on the reconstruction loss and is then adapted using perception supervision. For the predicted features, we also continue training from the same initial fit using only the reconstruction term in~\eqref{eq:codec_objectives}. The two objectives share the same receiver, sample order, augmentations, delays, and budgets. We sample delays and budgets independently from uniform distributions. After excluding empty histories, the adaptation stage comprises 7,283 updates on the real sequences and 493 on the simulated sequences. Both stages use AdamW with a learning rate of $10^{-4}$, a weight decay of 0.01, and a gradient norm limit of 35.

For each dataset and input representation, we rank three perception-guided codecs by each of the three metrics at both delays and both budgets. The codec with the lowest sum of the twelve ranks is used in all four conditions. For predicted features, we compare the selected codec with the reconstruction-only model obtained from the same initial fit.

\subsection{Effect of temporal prediction before compression}
\label{sec:ablations}
Table~\ref{tab:selected_temporal} compares uncompressed observations and predictions for the same vehicle queries. Both use the same roadside scans, paired camera images, and receiver.

\begin{table}[!htbp]
\centering\fontsize{8}{9.6}\selectfont
\caption{Effect of temporal prediction on uncompressed roadside features on V2X-Seq-SPD~\cite{v2xseq} and V2X-Sim~\cite{v2xsim}. Each pair of rows compares the two representations for the same queries and scan cutoff.}
\label{tab:selected_temporal}
\begin{tabular}{lrlrrr}
\toprule
Dataset & Delay (ms) & Roadside feature & mAP (\%) & AMOTA (\%) & AMOTP (m) \\
\midrule
V2X-Seq-SPD & 200 & Latest observation & 37.13 & 39.66 & 1.210 \\
V2X-Seq-SPD & 200 & Temporal prediction & 51.81 & 58.56 & 0.999 \\
\midrule
V2X-Seq-SPD & 400 & Latest observation & 28.06 & 23.08 & 1.384 \\
V2X-Seq-SPD & 400 & Temporal prediction & 46.88 & 54.94 & 1.067 \\
\midrule
V2X-Sim & 200 & Latest observation & 59.99 & 59.47 & 0.853 \\
V2X-Sim & 200 & Temporal prediction & 66.76 & 67.19 & 0.741 \\
\midrule
V2X-Sim & 400 & Latest observation & 51.25 & 47.84 & 0.976 \\
V2X-Sim & 400 & Temporal prediction & 59.41 & 58.26 & 0.893 \\
\bottomrule
\end{tabular}

\end{table}

As shown in Table~\ref{tab:selected_temporal}, the improvement due to temporal prediction is more pronounced at the longer delay. On SPD~\cite{v2xseq}, increasing the delay from 200 to 400\,ms reduces mAP from 37.13\% to 28.06\% when the latest observed features are used. With temporal prediction, mAP decreases from 51.81\% to 46.88\%. The gain from prediction consequently increases from 14.67 to 18.82 percentage points. On Sim~\cite{v2xsim}, the corresponding gain increases from 6.77 to 8.16 percentage points. At 400\,ms, AMOTA improves by 31.86 and 10.42 percentage points and AMOTP decreases by 0.317 and 0.083\,m on the two datasets, respectively.

For a system-level comparison on Sim~\cite{v2xsim}, we adapt HEAL~\cite{heal} to combine a PointPillars~\cite{pointpillars} roadside encoder and a Lift--Splat--Shoot~\cite{lss} camera encoder through pyramid fusion. We train the model for 40 epochs on all 4,600 synchronized training queries. At inference, it uses the paired image and the latest available scan, or the image alone for an empty history. For the same validation queries and evaluation region, the final model achieves 62.25\% and 52.66\% mAP at 200 and 400\,ms, respectively, compared with 66.76\% and 59.41\% for our uncompressed system. The differences of 4.51 and 6.74 percentage points reflect the combined effects of receiver architecture, training data, and temporal input.

\subsection{Temporal prediction and perception supervision under a message budget}
Table~\ref{tab:selected_codec} presents two comparisons at each message budget. The first compares observed and predicted features using a perception-guided codec trained for each representation. The second uses the same predicted features to compare reconstruction-only and perception-guided training.

\begin{table}[!htbp]
\centering\fontsize{8}{9.6}\selectfont
\caption{Car detection and tracking on V2X-Seq-SPD~\cite{v2xseq} and V2X-Sim~\cite{v2xsim} under equal message budgets. Latest and Predicted denote features from the latest eligible scan and features predicted for the query time, respectively. Perception adds classification and box regression losses to the reconstruction objective. Max. bytes gives the largest complete message, including headers and checksums.}
\label{tab:selected_codec}
\setlength{\tabcolsep}{4pt}
\begin{tabular}{lrrllrrrr}
\toprule
Dataset & Delay (ms) & Budget (B) & Feature & Supervision & mAP (\%) & AMOTA (\%) & AMOTP (m) & Max. bytes \\
\midrule
V2X-Seq-SPD & 200 & 25,000 & Latest & Perception & 37.68 & 43.98 & 1.288 & 18,221 \\
 &  &  & Predicted & Reconstruction & 32.62 & 31.43 & 1.508 & 18,230 \\
 &  &  & Predicted & Perception & 48.62 & 55.82 & 1.095 & 18,220 \\
\addlinespace[2pt]
 &  & 50,000 & Latest & Perception & 38.54 & 46.42 & 1.268 & 42,797 \\
 &  &  & Predicted & Reconstruction & 34.86 & 32.32 & 1.489 & 42,806 \\
 &  &  & Predicted & Perception & 49.66 & 57.39 & 1.041 & 42,796 \\
\midrule
V2X-Seq-SPD & 400 & 25,000 & Latest & Perception & 29.56 & 30.23 & 1.421 & 18,221 \\
 &  &  & Predicted & Reconstruction & 30.31 & 28.76 & 1.548 & 18,230 \\
 &  &  & Predicted & Perception & 43.83 & 51.14 & 1.161 & 18,220 \\
\addlinespace[2pt]
 &  & 50,000 & Latest & Perception & 30.26 & 32.78 & 1.405 & 42,797 \\
 &  &  & Predicted & Reconstruction & 31.90 & 29.69 & 1.534 & 42,806 \\
 &  &  & Predicted & Perception & 45.28 & 52.20 & 1.141 & 42,796 \\
\midrule
V2X-Sim & 200 & 25,000 & Latest & Perception & 52.10 & 52.37 & 1.019 & 18,256 \\
 &  &  & Predicted & Reconstruction & 30.32 & 22.07 & 1.638 & 18,276 \\
 &  &  & Predicted & Perception & 55.97 & 54.98 & 0.996 & 18,266 \\
\addlinespace[2pt]
 &  & 50,000 & Latest & Perception & 55.72 & 57.30 & 0.916 & 42,832 \\
 &  &  & Predicted & Reconstruction & 42.51 & 34.82 & 1.388 & 42,852 \\
 &  &  & Predicted & Perception & 59.61 & 59.96 & 0.891 & 42,842 \\
\midrule
V2X-Sim & 400 & 25,000 & Latest & Perception & 44.01 & 41.16 & 1.100 & 18,255 \\
 &  &  & Predicted & Reconstruction & 26.04 & 18.87 & 1.684 & 18,275 \\
 &  &  & Predicted & Perception & 49.22 & 46.58 & 1.094 & 18,265 \\
\addlinespace[2pt]
 &  & 50,000 & Latest & Perception & 47.45 & 45.39 & 1.036 & 42,831 \\
 &  &  & Predicted & Reconstruction & 37.09 & 29.74 & 1.478 & 42,851 \\
 &  &  & Predicted & Perception & 53.41 & 52.54 & 0.989 & 42,841 \\
\bottomrule
\end{tabular}

\end{table}

\paragraph{Temporal prediction at equal budgets}
With perception supervision, encoding the prediction yields higher mAP and AMOTA and lower AMOTP than encoding the latest observation in all eight settings (Table~\ref{tab:selected_codec}). At 25,000 bytes, increasing the delay from 200 to 400\,ms increases the mAP gain from 10.94 to 14.26 percentage points on SPD~\cite{v2xseq} and from 3.86 to 5.21 percentage points on Sim~\cite{v2xsim}. The same trend holds for both mAP and AMOTA at 50,000 bytes. Thus, the larger benefit of motion compensation at the longer delay persists after compression.

\paragraph{Effect of the compression objective}
The comparison on Sim~\cite{v2xsim} illustrates the influence of the compression objective. At 400\,ms and 25,000 bytes, the reconstruction-only codec achieves 26.04\% mAP for the predicted features. With perception supervision, mAP increases to 49.22\%, exceeding the 44.01\% obtained by compressing the latest observation with the same type of supervision. In all four simulated settings, only the perception-guided prediction outperforms the perception-guided observation in mAP.

For the selected models, adding perception supervision improves all three metrics over reconstruction alone in all eight settings (Table~\ref{tab:selected_codec}). At 400\,ms and 25,000 bytes, the mAP gains are 13.52 and 23.17 percentage points on the real and simulated sequences, respectively. The corresponding improvements in AMOTA are 22.38 and 27.71 percentage points.

\paragraph{Prediction gain relative to compression loss}
The comparison between Tables~\ref{tab:selected_temporal} and~\ref{tab:selected_codec} indicates how much of the gain from motion compensation remains after compression. On SPD~\cite{v2xseq}, compressed predictions outperform the latest uncompressed observations in mAP under all four conditions. At 400\,ms and 50,000 bytes, for example, compression reduces the mAP of the prediction by 1.60 percentage points, from 46.88\% to 45.28\%. Relative to the latest uncompressed observation, the resulting gain is 17.22 percentage points in mAP, with a reduction of 0.243\,m in AMOTP.

On Sim~\cite{v2xsim}, temporal prediction increases uncompressed mAP from 51.25\% to 59.41\% at 400\,ms. With a budget of 25,000 bytes, the compressed prediction yields 49.22\% mAP, exceeding the compressed observation (44.01\%) and falling short of the uncompressed observation (51.25\%). At 50,000 bytes, the loss due to compression decreases to 5.99 percentage points, leaving a net gain of 2.17 percentage points over the uncompressed observation. This is the only simulated setting with a positive net gain in mAP. At this operating point, mAP reaches 53.41\%, AMOTA improves by 4.71 percentage points, and AMOTP increases by 0.014\,m.

To examine the influence of scene composition on this comparison, we draw 10,000 paired bootstrap samples from the 19 complete validation scenes of Sim~\cite{v2xsim}. For each sample, we keep the models fixed, pool the detections, and recompute mAP. At 50,000 bytes, the 95\% percentile intervals for the mAP difference between the compressed prediction and the latest uncompressed observation are $[-3.35,2.74]$ and $[-0.36,4.78]$ percentage points at 200 and 400\,ms, respectively. Both intervals include zero, indicating that the sign of the estimated difference depends on the scenes sampled.

\subsection{Coding order for a single query time}
\label{sec:representations}
\label{sec:codingcontrols}
The preceding comparisons use the gated motion predictor. To evaluate the two coding orders in Section~\ref{sec:representation_choice} with a common estimate of the temporal derivative, we conduct a separate experiment on SPD~\cite{v2xseq} using the feature flow module adapted from FFNet~\cite{ffnet}. As illustrated in Fig.~\ref{fig:representation_comparison}, direct coding transmits the extrapolated feature, whereas separate coding transmits the base feature and its derivative for extrapolation at the vehicle. Table~\ref{tab:selected_representation} compares the two schemes using the same predictor, receiver, training schedule, and message budget.

\begin{table}[!htbp]
\centering\fontsize{8}{9.6}\selectfont
\caption{Comparison of the two coding orders on 3,316 validation queries from SPD~\cite{v2xseq} using a common derivative predictor adapted from FFNet~\cite{ffnet}. The target feature is the extrapolation at the query time. Parentheses indicate the fine channels assigned to the base and rate. For separate coding, the message size includes both streams and the enclosing header and checksum.}
\label{tab:selected_representation}
\begin{tabular}{rrlrrrr}
\toprule
Delay (ms) & Budget (B) & Representation & mAP (\%) & AMOTA (\%) & AMOTP (m) & Max. bytes \\
\midrule
200 & 25,000 & Base and rate ($1+1$) & 37.72 & 43.24 & 1.265 & 19,873 \\
 &  & Target feature & 46.75 & 55.32 & 1.137 & 18,373 \\
\addlinespace[2pt]
 & 50,000 & Base and rate ($2+3$) & 40.55 & 48.11 & 1.177 & 44,451 \\
 &  & Base and rate ($3+2$) & 38.18 & 44.20 & 1.229 & 44,451 \\
 &  & Base and rate ($4+1$) & 40.69 & 46.55 & 1.194 & 44,450 \\
 &  & Target feature & 48.45 & 57.47 & 1.070 & 42,949 \\
\midrule
400 & 25,000 & Base and rate ($1+1$) & 35.56 & 38.98 & 1.334 & 19,873 \\
 &  & Target feature & 43.67 & 51.37 & 1.174 & 18,373 \\
\addlinespace[2pt]
 & 50,000 & Base and rate ($2+3$) & 39.65 & 45.93 & 1.204 & 44,451 \\
 &  & Base and rate ($3+2$) & 36.44 & 40.84 & 1.291 & 44,451 \\
 &  & Base and rate ($4+1$) & 37.68 & 41.99 & 1.274 & 44,450 \\
 &  & Target feature & 44.39 & 51.62 & 1.151 & 42,949 \\
\bottomrule
\end{tabular}

\end{table}

For both coding orders, we match the amplitude of the extrapolated feature to that of the base feature. We compute the root mean square (RMS) over the channels and spatial cells of each pyramid level for each sample,
\begin{equation}
\label{eq:rms_normalization}
\begin{aligned}
\operatorname{RMS}(F)
  &=\sqrt{\operatorname{mean}_{c,\mathbf x}\!\left[F_c(\mathbf x)^2\right]},\\
\mathcal N_{F_k}(F)
  &=F\frac{\operatorname{RMS}(F_k)}
           {\operatorname{stopgrad}\!\left(\operatorname{RMS}(F)\right)},
\end{aligned}
\end{equation}
where $F_c(\mathbf x)$ is the value of the feature tensor $F$ in channel $c$ at cell $\mathbf x$, and $F_k$ is the latest observed feature at this level. The subscript of $\mathcal N$ identifies the base feature whose RMS is to be matched. The denominator is held constant during backpropagation by $\operatorname{stopgrad}$. If the RMS of either tensor falls below $\varepsilon_{\mathrm{amp}}=10^{-6}$, the operator returns its base feature.

With two eligible scans, the two coding orders apply the normalization in~\eqref{eq:rms_normalization} at different stages of extrapolation,
\begin{equation}
\label{eq:independent_derivative}
\begin{aligned}
\dot F_{k,\mathrm{FF}}
  &=\frac{\Pi_{\mathrm{FF}}\!\left(\mathcal G_{\mathrm{pc}}(X_{k-1},X_k)\right)}{h},\\
\widehat F_{q,\mathrm{lin}}
  &=F_k+a\dot F_{k,\mathrm{FF}},\\
\widehat F_{q,\mathrm{FF}}
  &=\mathcal N_{F_k}(\widehat F_{q,\mathrm{lin}}),\\
\widetilde F_{q,\mathrm{FF}}^{\mathrm{split}}
  &=\mathcal N_{\widetilde F_k}\!\left(
    \widetilde F_k+a\widetilde{\dot F}_{k,\mathrm{FF}}\right),
\end{aligned}
\end{equation}
where $X_{k-1}$ and $X_k$ are the two observed point clouds, and $h=\tau_k-\tau_{k-1}>0$ is their separation in seconds. The point cloud generator $\mathcal G_{\mathrm{pc}}$ from FFNet~\cite{ffnet} and our four-scale projection $\Pi_{\mathrm{FF}}$ produce a feature increment. Dividing by $h$ gives the rate $\dot F_{k,\mathrm{FF}}$. Over the horizon $a=t_q-\tau_k$ seconds, $\widehat F_{q,\mathrm{lin}}$ is the linear extrapolation. Direct coding encodes the normalized feature $\widehat F_{q,\mathrm{FF}}$. Separate coding reconstructs $\widetilde F_{q,\mathrm{FF}}^{\mathrm{split}}$ from the decoded base $\widetilde F_k$ and decoded rate $\widetilde{\dot F}_{k,\mathrm{FF}}$, using the decoded base for normalization.

When only one scan is available, both schemes transmit the observed feature. With two scans, separate coding in~\eqref{eq:independent_derivative} assigns one fine channel to each stream at 25,000 bytes. At 50,000 bytes, we vary the allocation of five fine channels and train a codec for each allocation. The two streams share codec parameters, and each carries four coarse channels. The reconstruction loss compares the combined, amplitude-matched output with the normalized uncompressed extrapolation.

Table~\ref{tab:selected_representation} shows that the best allocation for separate coding depends on the delay. At 50,000 bytes, the highest mAP is obtained with $4+1$ channels at 200\,ms and $2+3$ at 400\,ms. At the longer delay, assigning one more channel to the rate changes the allocation from $3+2$ to $2+3$ and increases mAP from 36.44\% to 39.65\%. Direct coding achieves 44.39\% mAP with a smaller maximum message size.

Direct coding improves mAP over the best tested allocation by 7.76 and 4.75 percentage points at 200 and 400\,ms, respectively, under the 50,000-byte budget. At 25,000 bytes, the corresponding gains are 9.03 and 8.11 percentage points. Direct coding also yields higher AMOTA and lower AMOTP than every tested allocation. For a single scheduled query, these results favor using the available channels to represent the extrapolated feature directly.

\subsection{Integration, gating, and prediction time}
To investigate the contributions of motion integration and feature gating, we compare the four predictor configurations in Table~\ref{tab:ablation} before compression. We replace the midpoint updates in~\eqref{eq:midpoint} with a single Euler step $\mathbf x-a\mathbf v(\mathbf x)$ and replace the learned gate in~\eqref{eq:transport} with a unit gate $g=1$, separately and in combination. All configurations use the same prespecified initialization and training budget. The integration comparison varies both the numerical scheme and the number of steps.

\begin{table}[!htbp]
\centering\fontsize{8}{9.6}\selectfont
\caption{Car detection with uncompressed roadside features on SPD~\cite{v2xseq} and Sim~\cite{v2xsim}. Entries are validation mAP (\%) for one fitted model per configuration and dataset. The mean gives equal weight to the four conditions.}
\label{tab:ablation}
\begin{tabular}{llrrrrr}
\toprule
& & \multicolumn{2}{c}{SPD (ms)} & \multicolumn{2}{c}{Sim (ms)} & \\
\cmidrule(lr){3-4}\cmidrule(lr){5-6}
Integration & Gate & 200 & 400 & 200 & 400 & Mean \\
\midrule
One Euler step & Unit & 51.78 & 46.28 & 65.18 & 58.56 & 55.45 \\
One Euler step & Learned & 51.99 & 46.40 & 66.92 & 58.76 & 56.02 \\
Midpoint steps & Unit & 51.80 & 47.05 & 66.95 & 58.65 & 56.11 \\
Midpoint steps & Learned & 51.81 & 46.88 & 66.76 & 59.41 & 56.21 \\
\bottomrule
\end{tabular}

\end{table}

The combination of midpoint integration and a learned gate achieves the highest mean mAP (56.21\%) across the four conditions. With the learned gate, the single Euler step gives slightly higher mAP at 200\,ms on both datasets. At 400\,ms, midpoint integration improves mAP by 0.48 percentage points on SPD~\cite{v2xseq} and 0.65 percentage points on Sim~\cite{v2xsim}. For the midpoint predictor at this delay, the unit gate gives the highest mAP on the real sequences and the learned gate gives the highest mAP on the simulated sequences.

The additional velocity evaluations in~\eqref{eq:midpoint} increase the computation time of the predictor. We measure the time from the input feature pyramid to the predicted features on one NVIDIA A100, synchronizing the GPU before and after prediction. These measurements cover queries with at least two available scans in the uncompressed evaluations. At 400\,ms with the learned gate, replacing the Euler step with midpoint integration increases the median prediction time from 5.21 to 12.47\,ms on the real sequences and from 6.17 to 12.80\,ms on the simulated sequences.

\subsection{Localization of moving cars}
To select representative examples of improved localization, we match detections with confidence scores of at least 0.3 to the nearest unmatched car within 4\,m in descending order of confidence. We consider visible cars traveling at least 2\,m/s at distances of 8 to 40\,m, with a match in all three outputs. We select cases in which both predictions reduce an initial error of at least 1\,m by at least 0.5\,m and yield errors of at most 1\,m. At 200 and 400\,ms, respectively, 424 of 1,258 (33.7\%) and 319 of 979 (32.6\%) matched instances meet these criteria on the real sequences, compared with 329 of 954 (34.5\%) and 256 of 638 (40.1\%) on the simulated sequences. For each condition, we choose the example closest to the median of the smaller of the two error reductions, using distinct scenes.

Compression reverses some of these improvements. At 400\,ms on the simulated sequences, 54 of 638 matched instances have a lower error after prediction and a higher error after compression than in the initial observation. In the case closest to the median increase (scene 36, query 60), the errors are 1.34, 1.27, and 1.50\,m, respectively. Tables~\ref{tab:selected_temporal} and~\ref{tab:selected_codec} cover all queries.

\begin{figure}[!htbp]
\centering
\includegraphics[width=0.87\textwidth]{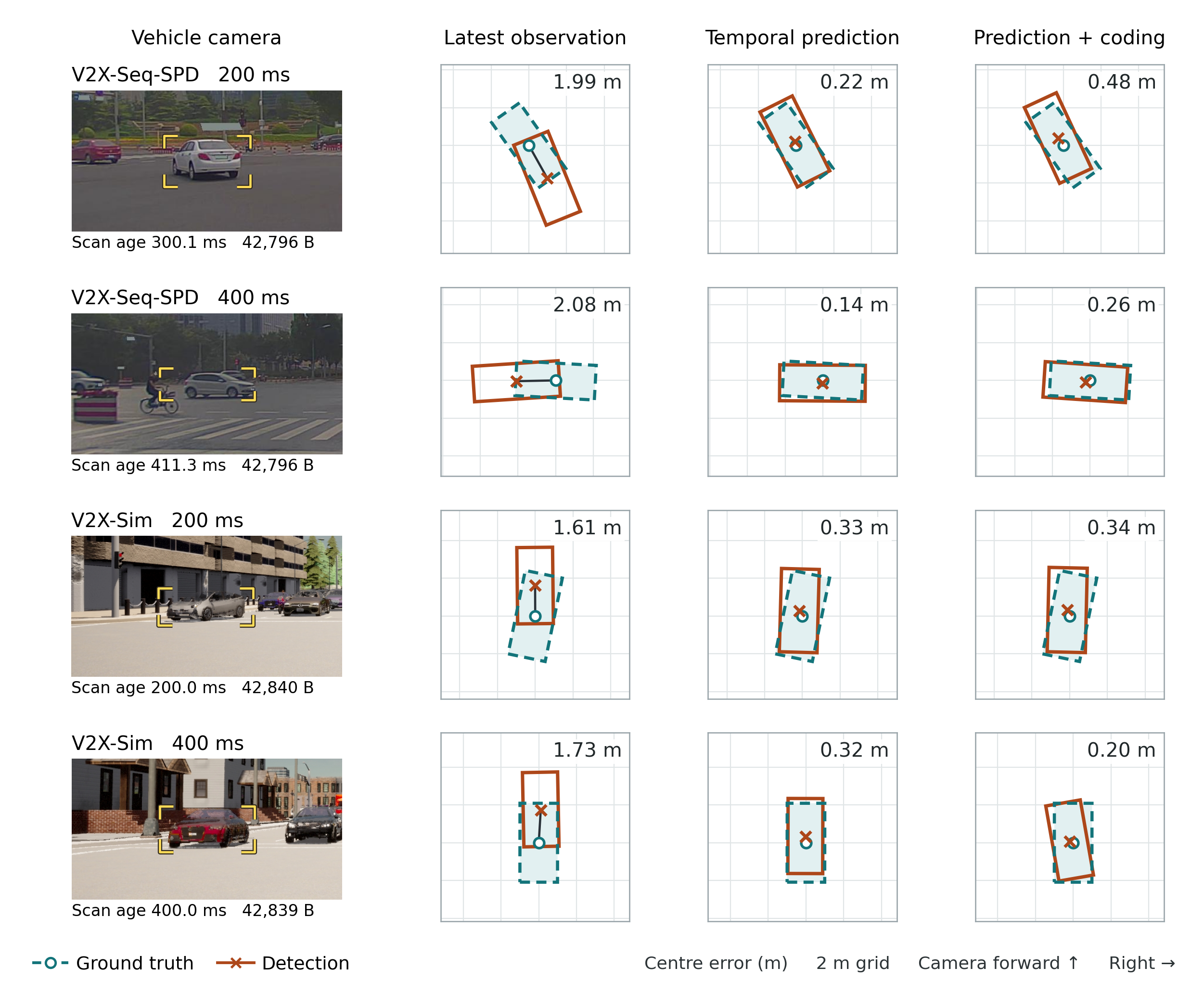}
\caption{\textbf{Localization of moving cars on V2X-Seq-SPD~\cite{v2xseq} and V2X-Sim~\cite{v2xsim} at delays of 200 and 400\,ms.} Yellow brackets mark cars with improved localization. The views compare the latest observation, prediction, and perception-guided reconstruction at 50,000 bytes. Dashed boxes and circles indicate ground truth. Solid boxes and crosses mark detections. The camera faces up the page. Labels give center error, scan age, and message size. Grid spacing is 2\,m.}
\label{fig:qualitative}
\end{figure}

\newpage
At 400\,ms (Fig.~\ref{fig:qualitative}), the center error for the crossing car on SPD~\cite{v2xseq} falls from 2.08 to 0.14\,m after prediction and is 0.26\,m after compression. For the approaching red car on Sim~\cite{v2xsim}, the errors are 1.73, 0.32, and 0.20\,m, respectively.

\section{Conclusion}
\label{sec:conclusion}
In this article, we proposed a temporal prediction and perception-guided compression method for cooperative 3D detection and tracking. The RSU estimates motion from successive LiDAR scans and transmits the predicted features for a scheduled query time. Classification and bounding box regression losses from the vehicle receiver guide compression of the multiscale features.

On V2X-Seq-SPD~\cite{v2xseq} and V2X-Sim~\cite{v2xsim}, the perception-guided codec trained on predicted features outperformed its counterpart trained on the latest observations at equal message budgets. The gains in mAP and AMOTA were larger at 400\,ms than at 200\,ms. With the prediction fixed, perception supervision improved all three metrics over reconstruction alone.

The gain in mAP from prediction exceeded the loss due to compression in all four real-world settings. On the simulated sequences, this occurred only at 400\,ms and 50,000 bytes. In this setting, AMOTP increased by 0.014\,m and the sign of the mAP difference varied across scene resamples.

With a common predictor adapted from FFNet~\cite{ffnet}, directly encoding the extrapolated features outperformed each tested allocation between the base feature and its derivative. The RSU in this study serves a single query time. Future work will investigate how one roadside transmission can serve vehicles requesting perception results at different times.

\bibliographystyle{unsrt}
\bibliography{reference}

\end{document}